\documentclass{ieeeaccess}
\usepackage{cite}
\usepackage{amsmath,amssymb,amsfonts}
\usepackage{algorithmic}
\usepackage{graphicx}
\usepackage{textcomp}

\usepackage{bm}
\makeatletter
\AtBeginDocument{\DeclareMathVersion{bold}
\SetSymbolFont{operators}{bold}{T1}{times}{b}{n}
\SetSymbolFont{NewLetters}{bold}{T1}{times}{b}{it}
\SetMathAlphabet{\mathrm}{bold}{T1}{times}{b}{n}
\SetMathAlphabet{\mathit}{bold}{T1}{times}{b}{it}
\SetMathAlphabet{\mathbf}{bold}{T1}{times}{b}{n}
\SetMathAlphabet{\mathtt}{bold}{OT1}{pcr}{b}{n}
\SetSymbolFont{symbols}{bold}{OMS}{cmsy}{b}{n}
\renewcommand\boldmath{\@nomath\boldmath\mathversion{bold}}}
\makeatother

\def\BibTeX{{\rm B\kern-.05em{\sc i\kern-.025em b}\kern-.08em
    T\kern-.1667em\lower.7ex\hbox{E}\kern-.125emX}}

\doi{}

\begin{document}

\title{Quantity-Aware Planning and Grasping for Efficient Multi-Food Packing}
\author{\uppercase{Prashant Kumar}\authorrefmark{1},
\uppercase{Weiwei Wan}\authorrefmark{1}\IEEEmembership{Senior Member, IEEE}, and \uppercase{Kensuke Harada}\authorrefmark{1,2},
\IEEEmembership{Fellow, IEEE}}

\address[1]{Department of System Innovation, Graduate School of Engineering Science, The University of Osaka, Toyonaka, Japan}
\address[2]{National Institute of Advanced Industrial Science and Technology (AIST), Tokyo, Japan}


\markboth
{Kumar \headeretal: Quantity aware multi-food packing}
{Kumar \headeretal: Quantity aware multi-food packing}

\corresp{Corresponding author: Prashant Kumar (e-mail: prashant.kumr22@gmail.com).}

\begin{abstract}

Robotic food packaging requires efficient handling of multiple soft and irregular food items while satisfying quantity constraints imposed by packaging tasks. Existing approaches primarily focus on single-object manipulation or multi-object grasping strategies that maximize retrieval efficiency without explicitly considering target quantities, task-level optimization, or execution uncertainty. This paper presents a quantity-aware multi-object picking framework for food packaging applications. The proposed method first segments individual food items and generates candidate multi-object clusters. An execution-aware cluster ranking strategy combines cluster's geometric evaluation and graspability assessment to identify reliable picking candidates. Building upon these scores, a partition-based planning algorithm performs global reasoning over alternative cluster combinations and selects an efficient sequence of actions that satisfies a desired target quantity while minimizing the number of picks. To improve robustness and tackle perception and manipulation uncertainty, a correction-aware replanning mechanism is introduced. Following each placement action, the system estimates the packing state and dynamically updates the remaining target quantity, enabling adaptive execution and early task termination when the desired count has been achieved. The proposed framework is validated on a real robotic food packaging system performing quantity-constrained packing of cluttered karaage pieces. The proposed method achieves 90–100\% success rates within a tolerance of $\pm1$ piece while reducing picking actions by up to 47\% and task completion time by 58\% compared with conventional single-object picking. Ablation studies further demonstrate the effectiveness of each module of our proposed approach.

\end{abstract}


\titlepgskip=-21pt

\maketitle
\thispagestyle{plain}
\pagestyle{plain}

\section{Introduction}
\label{sec:introduction}
\PARstart{T}{he} food packaging industry is undergoing rapid automation driven by increasing labor shortages, rising production demands, and the need for consistent product quality. Among various food manufacturing processes, the packaging of ready-to-eat meals and bento products remains particularly challenging due to the large variety of food items, their irregular geometries, and the quantity constraints imposed by packaging requirements. Unlike conventional industrial manipulation tasks involving rigid and standardized components, food packaging often requires robots to handle multiple soft or deformable food items while simultaneously maintaining high throughput and packaging accuracy. On top of the grasping challenges, many commercial packaging operations require robots to perform quantity based pick and place of individual food items into target containers. Examples include fried chicken pieces, nuggets, croquettes, pastries, tempura, and other irregularly shaped products that are packaged as discrete units rather than by weight. These products typically exhibit significant variations in shape, size, and orientation, while also being densely cluttered within source containers, creating challenges in perception, grasp planning, quantity control, and efficient task execution. Although this work focuses on the packaging of karaage, a popular fried chicken product commonly used in bento meals, the proposed framework is applicable to a broader class of single-piece food products exhibiting similar geometric and handling characteristics.

Robotic manipulation of food has advanced considerably in recent years through the development of specialized end effectors, sensing technologies, and data-driven manipulation strategies. Among these, soft robotic grippers have emerged as one of the most widely adopted solutions for handling delicate and deformable food products \cite{kumar2025temperature,wang2021circular,franco2024double,zhang2025integrating}. For instance, Kanegae et al. \cite{kanegae2020easily} introduced a circular-shell soft gripper capable of accommodating objects with diverse geometries, while Kumar et al. \cite{kumar2025temperature} proposed a temperature-driven multi-modal gripper that wraps around fragile food items such as tofu. Similarly, Franco et al. \cite{franco2024double} and Bo et al. \cite{bo2024design} developed tendon-driven scoop-type grippers for manipulating individual food items in confined environments. Beyond compliant grippers, researchers have explored tactile sensing to regulate grasping forces according to food properties \cite{Ishikawa_tactile,Yagawa_tactile,low2021sensorized}, as well as learning-based manipulation policies for food acquisition tasks such as scooping \cite{grannen2022scooping}. Ummadisingu et al. \cite{ummadisingu2022cluttered} further demonstrated clutter-aware food grasping by combining learning-based perception with grasp planning for single-piece food picking.
However, the majority of these systems focus on grasping individual food items and transferring them one at a time. While such approaches can achieve reliable manipulation, they often require a large number of repetitive pick-and-place operations when packaging multiple items, resulting in reduced throughput and increased execution time.

To improve efficiency, researchers have explored multi-object grasping and cluster-based manipulation approaches capable of simultaneously picking multiple objects from cluttered environments. These methods typically aim to maximize grasp success or increase the number of objects retrieved per action.
Although such strategies can reduce the number of required motions, they often lack explicit consideration of quantity-constrained packaging objectives\cite{wu2023efficient,sun2022multi, jiang2024multiple}. In practical food packaging tasks, the objective is not simply to retrieve as many items as possible, but rather to transfer the correct number of items while minimizing execution time and maintaining manipulation reliability.

Furthermore, many existing approaches rely on local decision-making strategies, where candidate grasp regions or object clusters are evaluated independently and selected sequentially\cite{ye2025only,chen2024multi}. Such greedy selection methods may lead to suboptimal action sequences, inefficient use of available clusters, or situations in which the remaining quantity requirement becomes difficult to satisfy. Consequently, there remains a need for task-level planning approaches that can globally reason about alternative picking sequences while simultaneously accounting for cluster quality, grasp feasibility, and quantity constraints.

To address these limitations, this paper proposes a quantity-aware multi-object picking framework for food packaging applications. The proposed system first segments individual food items from depth images and estimates the filling capacity of the target container. Candidate multi-object clusters are then generated and evaluated using a spatial coherence scoring strategy that favors compact and geometrically well-structured object groups. A graspability evaluation module subsequently assesses the physical feasibility of each cluster using grasp-specific metrics related to grasp stability and collision avoidance. These two evaluations are combined to generate execution-aware cluster scores that jointly capture geometric quality and grasp reliability.

Building upon these scores, a partition-based planning algorithm performs global reasoning over alternative cluster combinations and determines the optimal sequence of picking actions required to satisfy a target quantity. Unlike conventional greedy approaches, the proposed planner evaluates complete action sequences before execution, enabling task-level optimization and reducing the likelihood of inefficient or infeasible plans. Finally, a correction-aware replanning mechanism utilizes post-placement state estimation to dynamically update the remaining target count, allowing adaptive execution and early task termination when the desired quantity has already been achieved.

The proposed framework is experimentally validated using quantity-constrained karaage packaging tasks involving multiple container sizes and target quantities. Although karaage is used as the representative food product throughout this study, the underlying methodology is designed to generalize to a wider range of single-piece food packaging applications. Experimental results demonstrate that the proposed approach achieves reliable quantity-aware packaging while reducing the number of required picking actions compared with conventional single-object manipulation strategies. Furthermore, ablation studies highlight the contributions of the proposed spatial coherence scoring, graspability evaluation, and partition-based planning modules.

The main contributions of this work are summarized as follows:

1. A quantity-aware multi-object picking framework for food packaging that explicitly considers target quantity requirements and packaging efficiency.

2. An execution-aware cluster ranking strategy that combines a cluster's geometric evaluation and graspability assessment to identify reliable multi-object picking candidates.

3. A partition-based planning algorithm that globally evaluates alternative picking sequences and selects efficient action plans for quantity-constrained packaging tasks.

4. A correction-aware replanning mechanism that utilizes post-placement quantity estimation to adapt execution and support early task termination.

5. Experimental validation on cluttered food packaging scenarios demonstrating improved packaging efficiency and robustness across multiple container sizes.

\section{Related Research}
\Figure[t!][width = 0.99\textwidth]{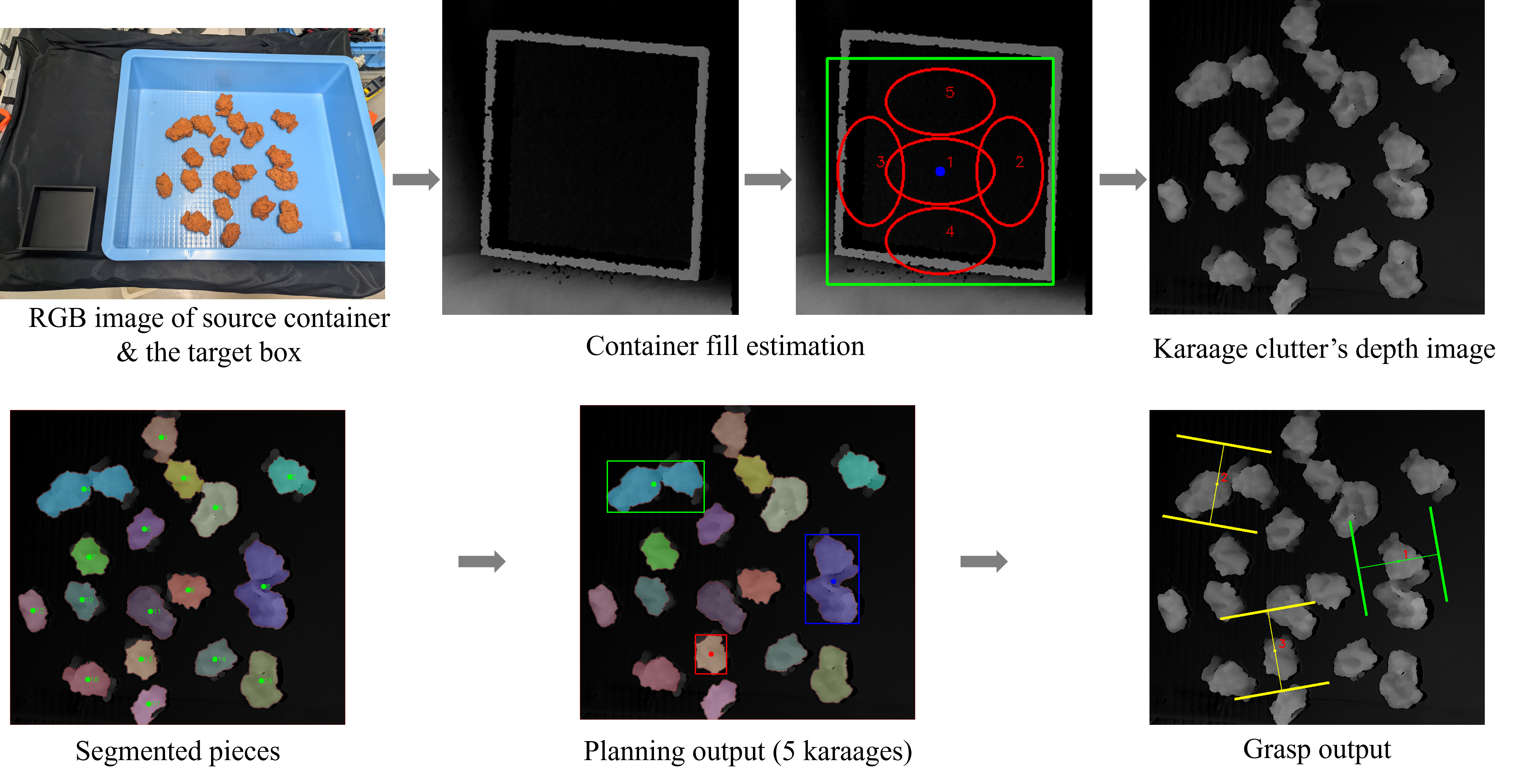}
{ \textbf{Concise overview of the proposed quantity-aware packaging pipeline. The system first estimates the required number of karaage pieces based on the target box dimensions and acquires a depth image of the source container. Instance segmentation is then performed to identify individual karaage pieces and candidate clusters. The planning module subsequently evaluates and ranks feasible clusters to be picked, and their corresponding grasp poses. Finally, it generates an optimised picking plan, which is executed by the robot.}\label{fig3}}

\Figure[t][width = 0.99\textwidth]{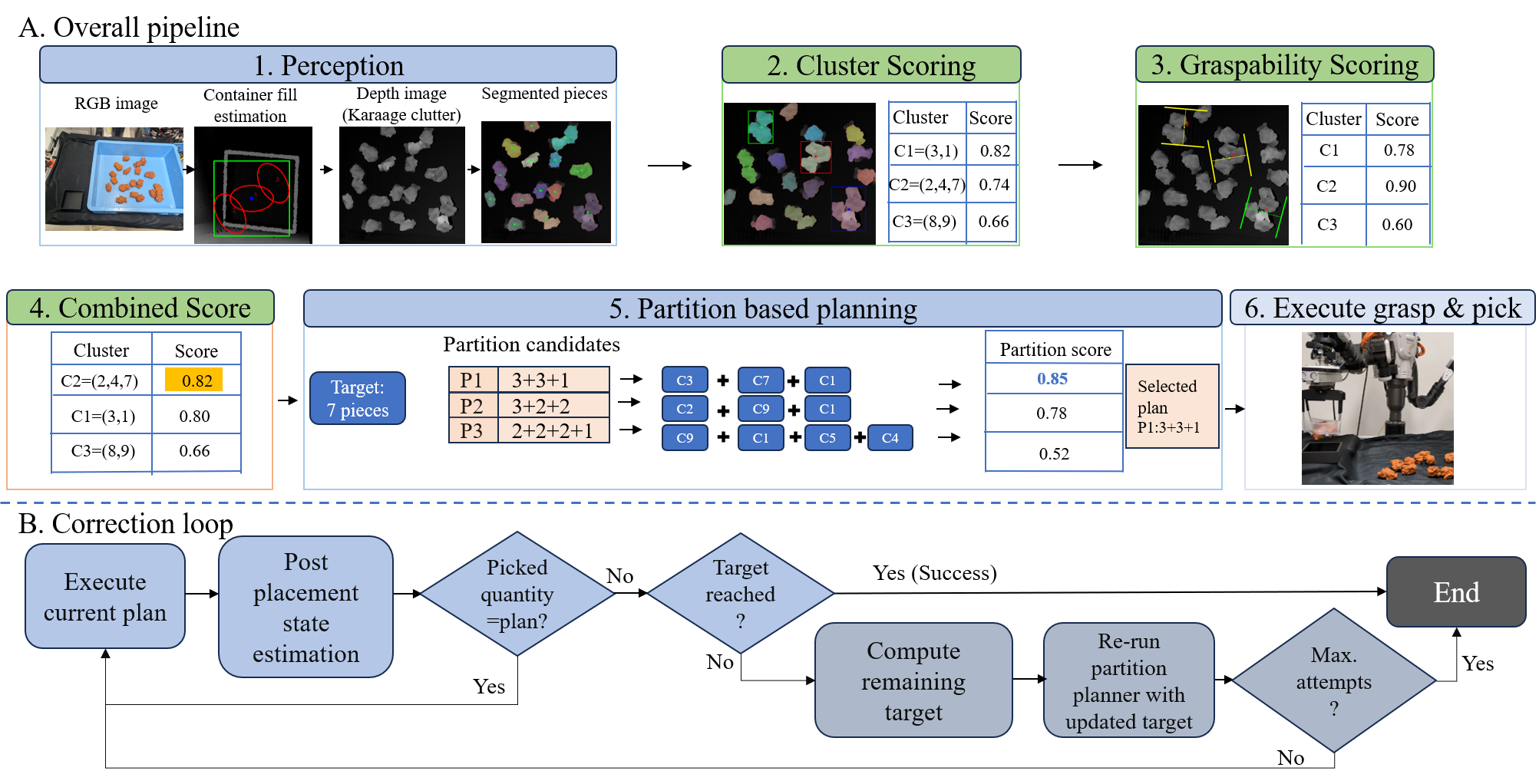}
{ \textbf{Detailed Overview of the proposed quantity-aware multi-food packaging framework. The pipeline first segments individual food items from the cluttered source container and generates candidate clusters(Perception). Each cluster is evaluated using geometric cluster scoring and execution-aware graspability scoring, which are combined to produce a unified cluster score. A partition-based planner then selects the optimal sequence of clusters to be picked up to satisfy the target quantity, minimize the number of grasps and execute a global level planning. During execution, a closed-loop correction mechanism monitors the packing outcome, updates the remaining target quantity, and replans when necessary until the desired quantity is achieved or the maximum number of correction attempts is reached (Correction loop).}\label{pipeline}}

\subsection{Robotic Food Packaging}

The automation of food packaging has attracted considerable attention in recent years due to increasing labor shortages, growing production demands, and the need for improved hygiene and consistency. Unlike conventional industrial manipulation tasks involving rigid and standardized components, food packaging requires robots to handle objects that exhibit significant variability in shape, size, stiffness, and surface properties. These characteristics make reliable robotic manipulation considerably more challenging, particularly when food products must be handled without causing damage or affecting product quality \cite{qiu2023evaluation}.

To address these challenges, researchers have proposed a wide variety of robotic food handling approaches. Compliant and soft robotic grippers have been extensively investigated due to their ability to passively conform to object geometries and distribute contact forces more uniformly, thereby reducing the risk of damaging fragile food products \cite{kumar2025temperature,wang2021circular,wangsoft,franco2024double,yamanaka2020development,kanegae2020easily,kumar2026team}. Other studies have focused on tactile sensing \cite{Ishikawa_tactile,Yagawa_tactile,low2021sensorized}, active-surface manipulation \cite{tincani2012velvet,he2025grasping}, and learning-based manipulation policies \cite{grannen2022scooping,ummadisingu2022cluttered} to improve grasp stability and adaptability when handling deformable food items.

Although these approaches have significantly improved robotic manipulation of individual food products, they primarily focus on reliable single-object grasping. Practical food packaging applications, however, often require multiple food items to be transferred simultaneously while satisfying prescribed quantity requirements and maintaining high packaging throughput.

\subsection{Multi-Object Food Picking}

Multi-object food picking efforts have mainly been focused on handling granular, chopped, or mildly entangled food products. Several specialised end effectors have been proposed for this purpose. Wang et al. \cite{wang2021scooping} developed a scooping gripper capable of collecting finely chopped cabbage, while Kuriyama et al. \cite{kuriyama2019wrapping} proposed a wrapping gripper for manipulating granular materials such as beans and corn. Ray et al. \cite{ray2020robotic} employed the Fast Graspability Evaluation (FGE) framework \cite{domae2014fast} to determine suitable pickup locations within piles of entangled herbs, and Takahashi et al. \cite{takahashi2025scu} introduced a reconfigurable scoop for handling powdered food materials.

Outside food packaging, multi-object grasping has also been extensively studied for warehouse automation and clutter removal, where robots seek to maximize the number of picked objects in a single grasp.
Jiang et al.\cite{jiang2024multiple} proposed a grasp planner for a multiple-vacuum cups gripper. He determined the position of the gripper and which suction cup to activate. Wu et al.\cite{wu2023efficient} uses a Reinforcement learning-based push grasping approach for objects in a clutter. He et al.\cite{he2025sequential} used a dexterous hand and performed sequential grasping up to two objects.

Although these methods improve manipulation efficiency, they are fundamentally quantity-unaware. Their objective is to retrieve as many objects as possible rather than satisfying a predefined target quantity, making them unsuitable for many food packaging applications where an exact number of food items must be placed into each container.

\subsection{Quantity-Constrained Food Picking}

Compared with conventional grasp planning, considerably less attention has been devoted to robotic systems that explicitly satisfy quantity constraints during food packaging. Existing work has primarily approached this problem through weight estimation rather than object counting. These work mainly focused on quantity aware picking of granular food items like rice, bean sprouts and spaghetti\cite{takahashi2021target,takahashi2021uncertainty,kumar2025replaceable}.
Again, for industrial automation, certain researchers have explored quantity-constrained food picking. Ye et al.\cite{ye2025only} proposed an approach of batch picking for standard industrial parts. Chen et al.\cite{chen2024multi} proposed an approach that generates a finger movement policy for a robotic hand to grasp multiple standard objects. The proposed approach struggled with 3 or more objects. 



For discrete food products such as fried chicken, nuggets, pastries, croquettes, and similar single-piece foods, efficient packaging requires simultaneously determining how many objects should be grasped in each action, which clusters should be selected, and in what order they should be executed, and the target pile is mildly or heavily cluttered. These planning considerations remain largely unexplored in existing robotic food packaging systems.

\section{Proposed method: Overall pipeline}
The overall system can be seen in Fig. 2. Before any task is carried out, a quick calibration step is executed where a few well-segregated karaage pieces are placed on the table. The system learns the average area and the average fitted ellipse for the karaage pieces. \\

The pipeline starts with the Phoxi camera, which takes a top-down view image and detects the target box, its contours and estimates the approximate number of karaage pieces that could fit in the target box via the ellipse fitting method. This is followed by the Phoxi camera generating a depth image of the overall karaage clutter. A good quality depth image with less noise is crucial for efficient further processing. Once a depth image of the overall clutter is generated, the pieces are segmented. Instance segmentation of cluttered karaage pieces is achieved using a marker-controlled watershed approach applied to depth images. This results in multiple IDs of karaage, where some are individual, segregated pieces, or individual but nearby pieces or occluded and overlapping pieces. Using the earlier calibration data, the system estimates how many pieces exist in an occluded cluster of karaages. Once the segmentation process is over, this data is passed on to our picking planner. This planner evaluates, scores and ranks all the karaage cluster candidates based on geometric compactness and spatial parameters, i.e. how well the karaages are grouped together.
A detailed explanation of this module has been presented in subsection III. B. These ranked cluster candidates are then passed onto the grasping module scores and ranks them on the basis of the ease of grasping or a low possibility of grasp failure. More details on this grasping module have been shared in subsection III. C. Once both these scores are evaluated, these cluster candidates are ranked based on this combined score (Final cluster score).\\

This is followed by the partition planner. It's responsible for a global-level planning of the cluster combinations to be picked. It ensures that high-quality clusters are picked while ensuring that the needed solutions remain in the later stages of picking, too. The scores assigned by this planner decide the final clusters to be picked and the order in which they have to be picked. Certain correcting loops have also put in place to adapt to accidental overfill/ underfill situations.
It is to be noted that this method has been developed with a simple parallel jaw gripper in mind. Since it has a fixed opening and closing, it often reduces the possible number of solutions as compared to a variable opening-width gripper. Although a fixed-width parallel jaw gripper is extremely common in various industries, we believe it's crucial that solutions be developed that are implementable via this gripper. 

Each of the mentioned modules can be found in great detail in the following subsections.

\subsection{Gripper}
A pneumatically operated, parallel jaw gripper was used for this method. This decision was made as a large number of industries use such grippers in daily automated picking and placing operations.

\Figure[t][width = 0.48\textwidth]{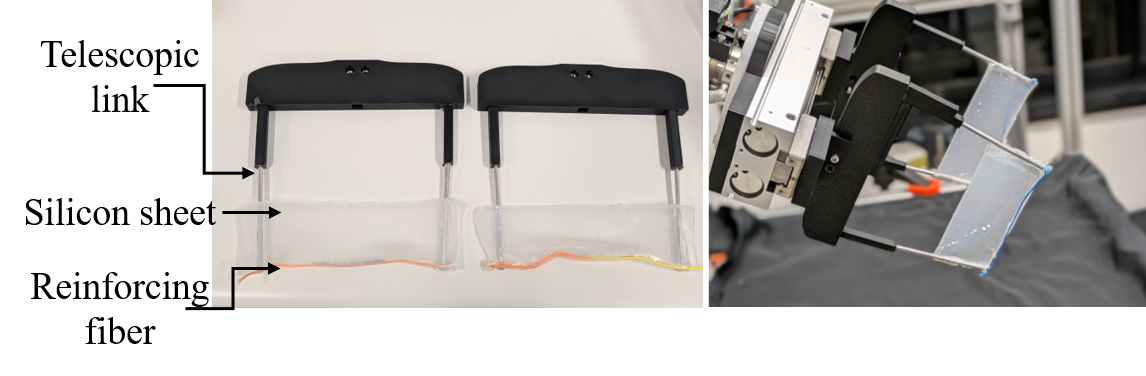}
{ \textbf{Developed telescopic link gripper for the picking task. 2mm thin shafts used for telescopic link achieving vertical adaptability. A 2mm thin silicon sheet attached between shaft to grasp various quantities.}\label{gripper}}
The developed gripper features vertically adaptable telescopic links as shown in Fig. \ref{gripper} This allows them to operate in a cluttered environment from a top-down approach without damaging any target object. Moreover, these links are only 1.5mm thick. Such a small footprint allows for easy entry into cluttered spaces and picking up a specific number of karaages from any cluster, given there's a 2mm clearance between the objects. Finally, there it contains a 120mm X 30mm silicon strip. This was made with ecoflex-50 and has a thickness of 2mm. This silicon strip encloses and grasps the required number of karaages with ease. It's true advantage lies in it's equally good grasping performance of 1 to 5 pieces due to its adaptable and conforming nature.\\
\noindent
The advantages of the developed gripper can be summarised as follows: \\
1. Small footprint: Allows of great ease of entry in cluttered spaces\\
2. Vertical adaptability: Prevents damage to the target object while working in the clutter\\
3. Grasping adaptability: The silicon sheets allow effective grasps for various-sized clusters (1-5 pieces observed for this size)

\Figure[t][width = 0.99\textwidth]{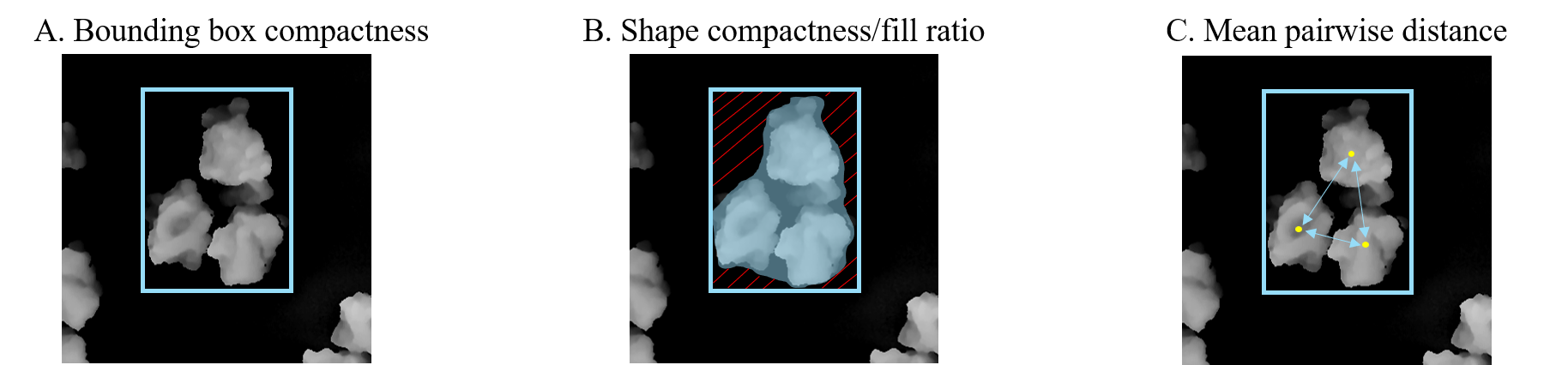}
{ \textbf{Cluster evaluation process used for geometric cluster scoring. Each candidate cluster is evaluated based on three geometric criteria: A. Bounding box compactness, which favors clusters with a smaller spatial footprint; B. Fill ratio, which measures how efficiently the cluster occupies its bounding region; and C. Mean inter-object distance, which quantifies the spatial coherence between neighboring karaage pieces. These metrics are combined to produce a cluster score used to rank candidate multi-object picking clusters.}\label{cluster_scoring}}

\subsection{Picking planner}
Once the segmentation process is completed, the detected karaage instances and their geometric attributes are passed to the picking planner. The role of this planner is to analyze the spatial arrangement of these instances and generate candidate multi-object clusters that can be picked efficiently in a single grasp.

The planner systematically evaluates, scores, and ranks all feasible karaage cluster candidates based on geometric compactness and spatial coherence, i.e., how well individual karaage pieces are grouped together in the workspace. Rather than treating each item independently, the planner explicitly searches for sets of items that can be collectively grasped or manipulated, enabling multi-object picking.

Each candidate cluster is first validated against gripper feasibility constraints, such as maximum allowable width, effective grasp length, and inter-object spacing. Only clusters that can be physically accessed by the gripper are retained for further evaluation.\\
A key advantage of our system lies in the use of a narrow-profile gripper, which significantly relaxes spatial constraints. The gripper can operate with minimal clearance (around 2mm), enabling it to access tightly packed regions and form clusters that would be infeasible for conventional parallel-jaw grippers. This allows the planner to consider densely packed, compact clusters, increasing the likelihood of multi-object picking.

\subsubsection{Cluster Filtering and Scoring}

Each feasible cluster is assigned a \textit{planning score} that reflects its geometric suitability for multi-object picking. The objective of this scoring is to prioritize clusters that are compact, well-structured, and spatially coherent, thereby increasing the likelihood of stable and efficient multi-object grasping.

Given a set of segmented karaage instances, candidate clusters are first generated and filtered based on gripper feasibility constraints. Among these feasible candidates, each cluster is evaluated using a combination of geometric features:

\begin{itemize}
    \item \textbf{Bounding box compactness} ($A_{\text{norm}}$): 
    This term represents the normalized area of the minimum bounding box enclosing the cluster. Clusters with smaller spatial footprint are preferred, as they indicate tighter grouping of items and better compatibility with the gripper.

    \item \textbf{Shape regularity / fill ratio} ($F_{\text{norm}}$): 
    This term measures how densely the karaage pieces occupy the bounding region. It is defined as the ratio of the total area of the instances within the cluster to the area of the bounding box. Higher values indicate well-packed clusters with minimal empty space.

    \item \textbf{Mean inter-object distance} ($D_{\text{norm}}$): 
    This term captures the average pairwise distance between karaage centers within the cluster. Lower values correspond to clusters with reduced internal spread, which are more suitable for simultaneous grasping.
\end{itemize}

All features are normalized to the range $[0,1]$ to ensure consistent contribution. The overall cluster score is computed as:

\begin{equation}
S_{\text{cluster}} = \alpha (1 - A_{\text{norm}}) + \beta F_{\text{norm}} + \gamma (1 - D_{\text{norm}})
\end{equation}

where $\alpha$, $\beta$, and $\gamma$ are weighting coefficients that balance the influence of compactness, shape regularity, and spatial coherence, respectively. These weights are empirically selected and kept constant across all experiments. We valued a compact bounding box as it presents a tighter packing of karaage pieces while reducing grasping failure chances. Hence we used $\alpha$=0.4, $\beta$=0.3 and $\gamma$=0.3.

The resulting score assigns higher values to clusters that are tightly packed, spatially compact, and internally cohesive. All candidate clusters are subsequently ranked in descending order based on $S_{\text{cluster}}$, and this ranking is used in the downstream planning stage to construct efficient multi-action picking sequences.

\Figure[t][width = 0.99\textwidth]{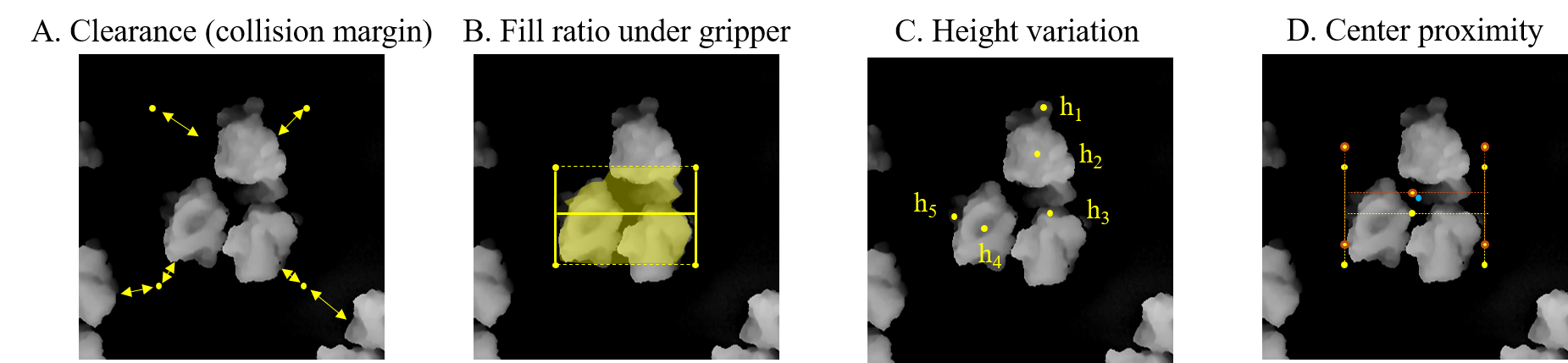}
{ \textbf{Grasp evaluation process used for graspability scoring. Each candidate grasp is evaluated based on four execution-oriented criteria: A. Rod clearance, which measures the minimum distance between the gripper rods and neighboring food items to reduce collision risk; B. Gripper fill ratio, which measures how effectively the selected cluster occupies the gripper workspace; C. Height variation, which quantifies the depth consistency of the grasped food items to promote stable multi-object grasping; and D. Grasp-center proximity, which measures the distance between the grasp point and the cluster centroid to favor balanced grasps. These metrics are combined to produce a graspability score used to rank candidate multi-object grasp poses.}\label{grasp_scoring}}

\subsection{Grasping planner}

While the planning score ensures that karaage pieces are grouped in geometrically favorable clusters, it does not guarantee that such clusters can be reliably grasped. In cluttered environments, a cluster that appears compact may still be difficult to manipulate due to occlusions, uneven surfaces, or unfavorable grasp positions. Therefore, a second stage of evaluation is introduced to assess the \textit{graspability} of each cluster.

The graspability module evaluates multiple candidate grasp poses for each cluster and assigns a score based on the physical feasibility and stability of the grasp. The goal is to prioritize grasps that are collision-free, well-centered, and capable of securely lifting multiple items without causing unintended slippage or disturbance. This stage effectively bridges the gap between geometric planning and real-world execution.

\vspace{0.5em}

\noindent
\textbf{Graspability Score Formulation}

For each cluster, a set of grasp candidates is generated using the depth image and gripper model. Each candidate is evaluated based on the following parameters:

\begin{itemize}
    \item \textbf{Clearance} ($C_{\text{norm}}$): 
    This term represents the minimum distance between the gripper and surrounding objects outside the target cluster. It ensures collision-free insertion of the gripper. The clearance is capped and normalized, where higher values indicate safer grasps with lower risk of collision.

    \item \textbf{Fill ratio} ($F_{\text{norm}}^{g}$): 
    This term measures how much of the gripper’s active region is occupied by karaage pieces. It is computed as the ratio of occupied pixels (or projected area) within the gripper footprint. Extremely low values indicate weak grasps (insufficient contact), while very high values may indicate overcrowding. The normalization encourages balanced occupancy.

    \item \textbf{Height variation} ($H_{\text{norm}}$): 
    This term captures the variation in depth values within the grasp region. Lower variation corresponds to a more uniform surface, which improves grasp stability. High variation may lead to uneven force distribution and unstable pickups.

    \item \textbf{Center proximity} ($D_{\text{norm}}^{c}$): 
    This term measures the distance between the grasp center and the centroid of the cluster. Grasps closer to the cluster center are preferred, as they provide better balance and reduce the likelihood of partial pickup or object spillage.
\end{itemize}

All parameters are normalized to the range $[0,1]$. The graspability score for a candidate grasp is computed as:

\begin{equation}
S_{\text{grasp}} = a \, C_{\text{norm}} + b \, F_{\text{norm}}^{g} + c (1 - H_{\text{norm}}) + d (1 - D_{\text{norm}}^{c})
\end{equation}

where $a$, $b$, $c$, and $d$ are weighting coefficients that balance safety, occupancy, stability, and centering, respectively. These weights are empirically chosen and kept constant across all experiments. We prioritized clearance and center proximity to ensure a stable grasp; hence, the weighting coefficients were a=0.3, b=0.2, c=0.2 and d=0.3.

For each cluster, the grasp candidate with the highest $S_{\text{grasp}}$ is selected as the representative grasp, and its score is used as the cluster's graspability score.

\vspace{0.5em}

\noindent
\textbf{Integration with Planning}

The final score for each cluster combines both geometric and graspability evaluations:

\begin{equation}
S_{\text{final}} = \lambda \, S_{\text{cluster}} + (1 - \lambda) \, S_{\text{grasp}}
\end{equation}

where $\lambda$ is a weighting factor (set to $0.5$ in this work) that balances planning and execution considerations.

Each cluster is then ranked based on this final score. This combined scoring ensures that selected clusters are not only geometrically optimal but also physically graspable, enabling robust multi-object picking in cluttered environments.

\subsection{partition planner}

While cluster scoring and graspability evaluation identify geometrically favorable and physically executable cluster candidates, they do not, by themselves, guarantee an optimal sequence of actions to achieve a desired target count. In multi-object picking, early greedy decisions can lead to suboptimal or even infeasible outcomes, especially in cluttered environments where cluster availability is constrained. Therefore, we introduce a \textit{partition-based planning} module that performs global reasoning over complete action sequences before execution.

Given a target number of karaage pieces to be picked, the planner explores multiple \textit{partitions} of the target, where each partition represents a decomposition of the target into a sequence of cluster picks. For example, a target of $7$ pieces may be achieved through combinations such as:
\[
7 = 3 + 2 + 2, \quad 7 = 3 + 2 + 1 + 1, \quad 7 = 2 + 2 + 2 + 1.
\]
Each partition corresponds to a candidate execution plan composed of clusters selected from the previously evaluated set.

\vspace{0.5em}

\subsubsection{Plan Generation and Feasibility}
For each partition, the planner attempts to construct a valid sequence of clusters such that:
\begin{itemize}
    \item Each cluster size matches an element of the partition,
    \item Selected clusters do not spatially overlap (i.e., no karaage instance is used more than once),
    \item Each cluster has a valid grasp candidate from the graspability evaluation stage.
\end{itemize}

Only partitions that satisfy these constraints are considered feasible plans. This ensures that the planner reasons over \textit{complete and executable} action sequences rather than isolated cluster selections.

\vspace{0.5em}

\subsubsection{Plan Scoring}
To evaluate the quality of each feasible plan, we aggregate the scores of the constituent clusters. Let $S_{\text{final}}^{(i)}$ denote the final score (from combined cluster and graspability evaluation) of the $i$-th cluster in a plan of length $n$. The overall plan score is defined as:

\begin{equation}
S_{\text{plan}} = \frac{1}{2} \cdot \frac{1}{n} \sum_{i=1}^{n} S_{\text{final}}^{(i)} \;+\; \frac{1}{2} \cdot \min_{i \in \{1,\dots,n\}} S_{\text{final}}^{(i)}.
\end{equation}

The first term captures the \textit{average quality} of the plan, while the second term penalizes plans that contain a single weak cluster. This formulation encourages \textbf{balanced plans} in which all actions are reliable, rather than plans that include high-scoring clusters but suffer from one poor-quality step.

\vspace{0.5em}

\noindent
\textbf{Global Plan Selection}

All feasible partitions are evaluated using the above scoring function, and the optimal plan is selected as:

\begin{equation}
\mathcal{P}^{*} = \arg\max_{\mathcal{P}} \; S_{\text{plan}}(\mathcal{P}),
\end{equation}

where $\mathcal{P}$ denotes a candidate partition. This global optimization allows the planner to compare alternative decompositions holistically, rather than committing to locally optimal decisions.

\vspace{0.5em}

\noindent
\textbf{Advantages of Partition-Based Planning}

The proposed approach provides several key advantages:

\begin{itemize}
    \item \textbf{Global reasoning:} Unlike greedy strategies that select clusters sequentially, the planner evaluates entire action sequences before execution, avoiding early decisions that could lead to infeasible or inefficient outcomes.
    
    \item \textbf{Robustness:} By explicitly considering all valid partitions, the planner can avoid dead-end configurations where the remaining target cannot be satisfied by available clusters.
    
    \item \textbf{Balanced execution:} The inclusion of a minimum-score term ensures that all steps in the plan are reliable, reducing the likelihood of failure in later stages.
    
    \item \textbf{Efficiency:} The planner naturally favors partitions with fewer actions (larger clusters), leading to reduced execution time and improved throughput.
\end{itemize}

Overall, the partition-based planner enables the system to transition from local cluster selection to \textbf{task-level optimization}, ensuring that multi-object picking is both efficient and robust in cluttered environments.
\subsection{Correction loops}
While the proposed planning framework generates an efficient sequence of picking actions, execution uncertainties remain unavoidable in practical food-handling scenarios. Variations in object shape, partial occlusions, perception errors, and grasp failures may cause the number of retrieved karaage pieces to differ from the planned quantity. Consequently, even an optimal plan may not always achieve the desired packing count after execution.

To improve robustness against such uncertainties, a correction and replanning mechanism is incorporated into the proposed framework. Rather than assuming perfect execution, the system continuously evaluates the packing state after each pick-and-place action and updates the remaining quantity requirement accordingly. This enables the robot to compensate for under-picking or over-picking events and adapt its future actions based on the actual packing outcome.

After every placement operation, the packed container is re-observed and the number of karaage pieces currently present in the box is estimated. Let $(N_t)$ denote the target quantity and $(N_c)$ denote the current quantity detected inside the container. The remaining quantity requirement is computed as

$[N_r = N_t - N_c]$

where $(N_r)$ represents the number of additional karaage pieces required to satisfy the packing objective.

If $(N_r > 0)$, the perception, clustering, scoring, and partition-planning modules are executed again using the updated quantity requirement. A new picking plan is then generated specifically for the remaining pieces. This allows the system to dynamically recover from unsuccessful grasps, missed objects, or quantity estimation errors encountered during previous actions.

Conversely, if $(N_r \leq 0)$, the task is immediately terminated and the current box is accepted as complete. This early-stopping criterion prevents unnecessary manipulation actions and avoids additional grasp attempts once the quantity requirement has been satisfied.

The resulting closed-loop execution strategy enables the proposed system to perform quantity-aware food packaging under realistic manipulation uncertainties. By continuously integrating execution feedback into the planning process, the framework maintains high packing accuracy while minimizing unnecessary corrective actions.

\begin{figure}[t]
\hspace*{-3mm}%
\includegraphics[width=0.40\textwidth]{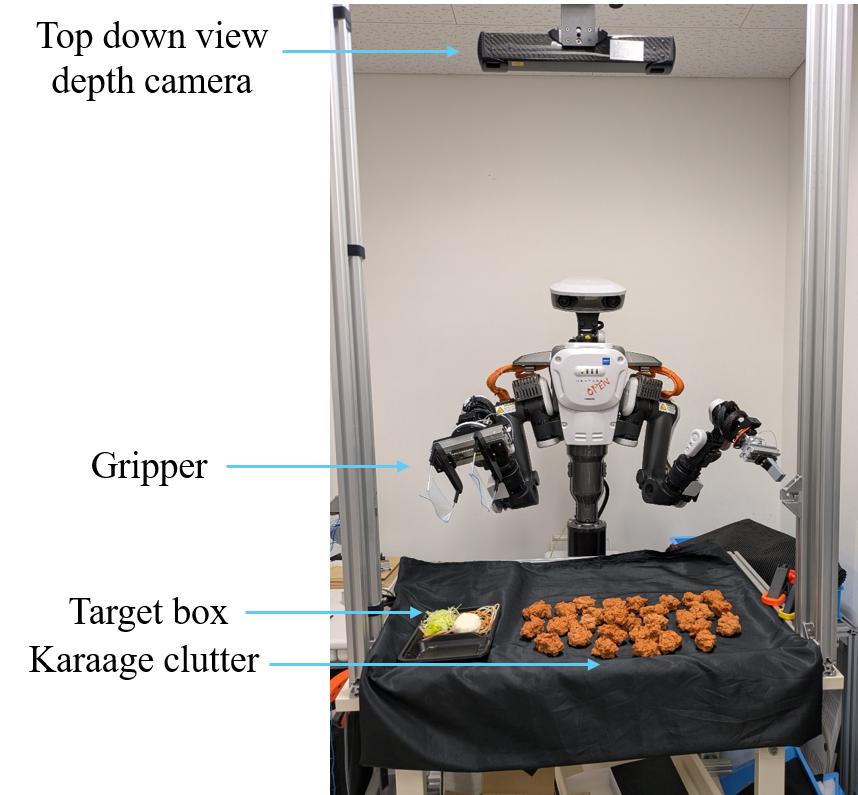}

\caption{\textbf{Experimental setup of the proposed multi-karaage packaging system. A PhoXi 3D camera was used for depth acquisition, while the proposed gripper mounted on the robot's right arm performed grasping operations. The source container containing cluttered karaage pieces was placed in front of the robot, and the target bento box was positioned to the robot's right.}}
\label{experimental_setup}
\end{figure}

\begin{table*}[t]
\centering
\caption{Planning and packing results.}
\label{tab:planning_results}

\footnotesize
\renewcommand{\arraystretch}{1.25}
\setlength{\tabcolsep}{4pt}

\begin{tabular}{|c|c|c|c|c|c|c|}
\hline

\textbf{Box (mm)} &
\textbf{Target Pieces} &
\textbf{Actual Pieces} &
\textbf{Mean Abs. Error} &
\textbf{Planned Actions} &
\textbf{Normalized Efficiency} &
\textbf{Capacity Utilization} \\


\hline

100$\times$100 &
3.0 &
3.25 &
0.58 &
1.75 &
83.41\% &
1.08 \\
\hline

120$\times$120 &
5.0 &
5.11 &
0.33 &
2.67 &
84.89\% &
1.02 \\
\hline

150$\times$150 &
7.0 &
7.28 &
0.28 &
3.14 &
82.54\% &
1.04 \\
\hline

\end{tabular}

\end{table*}

\begin{table*}[t]
\centering
\caption{Execution results.}
\label{tab:execution_results}

\footnotesize
\renewcommand{\arraystretch}{1.45}
\setlength{\tabcolsep}{4pt}

\begin{tabular}{|c|c|c|c|c|c|c|c|}
\hline

\textbf{Box (mm)} &
\textbf{Planned Actions} &
\textbf{Executed Actions} &
\textbf{Correction Used} &
\textbf{Over Pick Rate} &
\textbf{Under Pick Rate} &
\textbf{Avg. Action/Piece} &
\textbf{Action Efficiency} \\


\hline

100$\times$100 &
1.75 &
2.00 &
20\% &
33.3\% &
8.3\% &
0.67 &
0.87 \\
\hline

120$\times$120 &
2.67 &
2.78 &
10\% &
22.2\% &
11\% &
0.56 &
0.96 \\
\hline

150$\times$150 &
3.14 &
3.71 &
30\% &
20\% &
0\% &
0.53 &
0.84 \\
\hline

\end{tabular}

\end{table*}

\begin{table*}[t]
\centering
\caption{Overall packaging performance.}
\label{tab:overall_results}

\footnotesize
\renewcommand{\arraystretch}{1.45}
\setlength{\tabcolsep}{4pt}

\begin{tabular}{|c|c|c|c|c|c|c|}
\hline

\textbf{Box (mm)} &
\textbf{Success Rate ($\pm1$)} &
\textbf{Exact Fill Rate} &
\textbf{Time(s)} &
\textbf{Throughput (box/min)} &
\textbf{Packing Efficiency} &
\textbf{Norm. Packing Efficiency} \\


\hline

100$\times$100 &
90\% &
59.4\% &
21.2 &
2.83 &
66.84\% &
83.41\% \\
\hline

120$\times$120 &
100\% &
70\% &
29.47 &
2.03 &
69.44\% &
84.89\% \\
\hline

150$\times$150 &
100\% &
80\% &
39.33 &
1.52 &
63.18\% &
82.54\% \\
\hline

\end{tabular}

\end{table*}

\section{Experiments}
Two experiments were conducted to evaluate the effectiveness, robustness and overall performance of our developed method. A performance evaluation and an ablation study. They have been discussed in detail in the following:
\subsection{Peformance Evaluation}
\subsubsection{Experimental Setup}

The experimental setup can be seen in Fig. \ref{experimental_setup}. A Nextage robot was used for the experiments and the developed gripper was attached to it's right arm.To evaluate the effectiveness of the proposed quantity-aware food packaging framework, experiments were conducted using three target containers of different sizes: (100 X 100) mm, (120 X 120) mm, and (150 X 150) mm. These container sizes corresponded to target packing quantities of 3, 5, and 7 karaage pieces, respectively. For each trial, karaage pieces were randomly distributed within the source container to create realistic cluttered configurations. The proposed perception, planning, grasp selection, and correction modules were then executed to autonomously transfer karaage pieces from the source container into the target box.

The objective of the experiment was to evaluate the system's ability to satisfy quantity requirements while maintaining efficient task execution and effective space utilization. In addition to quantity accuracy, the experiment assessed the ability of the planner to reduce the number of required picking actions through multi-object grasping and adaptive replanning.

\subsubsection{Evaluation Metrics}

The proposed framework was evaluated using three categories of metrics.

Planning and packing metrics (Table 1) included the average number of pieces packed, mean absolute quantity error, planned actions, normalized packing efficiency, and container capacity utilization. The normalized packing efficiency represents the ratio between the occupied area of the packed karaage and the estimated optimal container utilization obtained from the calibration procedure.

Execution metrics (Table 2)included the number of executed actions, correction action frequency, over-pick rate, under-pick rate, average actions per packed piece, and action efficiency. These metrics evaluate the effectiveness of the planning strategy under real execution uncertainties.

Overall performance metrics (Table 3) included success rate within ($\pm1$) piece of the target quantity, exact fill rate, task completion time, throughput, and packing efficiency.

\begin{table*}[h]
\centering
\caption{Ablation study results for the 150 mm box (target: 7 karaage pieces).}
\label{tab:ablation_results}

\footnotesize
\renewcommand{\arraystretch}{1.45}
\setlength{\tabcolsep}{4pt}

\begin{tabular}{|c|c|c|c|c|c|c|c|}
\hline

\textbf{Method} &
\textbf{Plan Success} &
\textbf{Planned Actions} &
\textbf{Executed Actions} &
\textbf{Actual Pieces} &
\textbf{Avg. Action/} &
\textbf{Success Rate} &
\textbf{Time(s)} \\


&
\textbf{Rate} &
&
&
\textbf{Picked} &
\textbf{Piece} &
\textbf{($\pm1$)} &
\\

\hline

\textbf{Ours}
& \textbf{100\%}
& \textbf{3.14}
& \textbf{3.71}
& \textbf{7.28}
& \textbf{0.53}
& \textbf{100\%}
& \textbf{39.33}
\\
\hline

Planning Ablation
& 60\%
& 3.20
& 3.80
& 7.30
& 0.52
& 60\%
& 40.28
\\
\hline

Grasping Ablation
& 100\%
& 3.18
& 5.50
& 6.25
& 0.88
& 70\%
& 58.30
\\
\hline

Single-pick
& 100\%
& 7.00
& 7.20
& 7.40
& 0.97
& 100\%
& 94.20
\\
\hline

\end{tabular}

\end{table*}

\Figure[h][width = 0.45\textwidth]{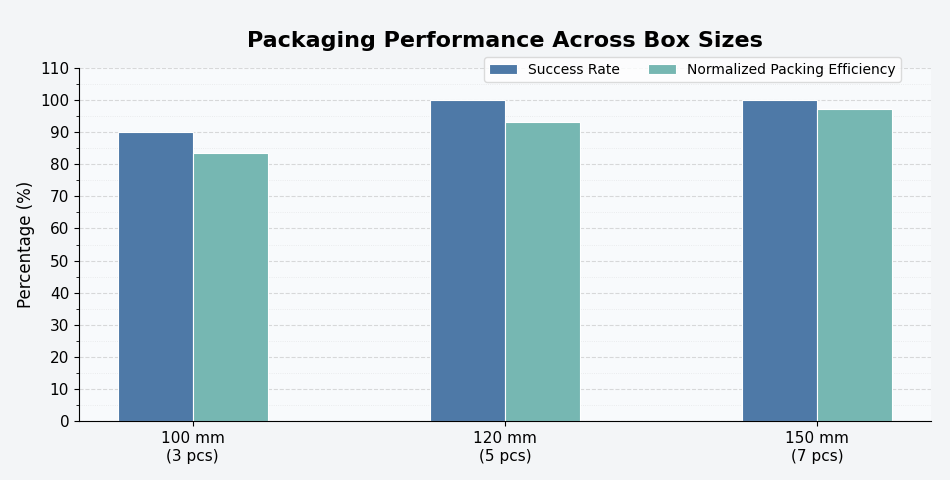}
{ \textbf{Success rate and normalized packing efficiency of the proposed approach across target container of three different sizes.}\label{fig3}}

\Figure[h][width = 0.45\textwidth]{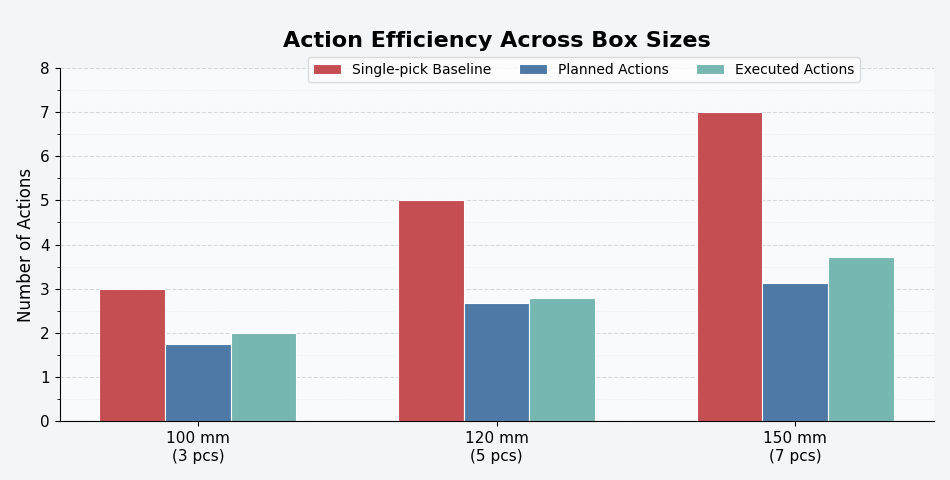}
{ \textbf{Action efficiency of the proposed approach. A comparison of planned number of actions, executed actions and the baseline single pick approach can be seen here.}\label{fig3}}

\subsubsection{Results and Discussion}

Table 1, 2 and 3 summarize the experimental results for the three target box sizes. The proposed framework achieved success rates of 90\%, 100\%, and 100\% for the 100 mm, 120 mm, and 150 mm boxes, respectively, when evaluated using a tolerance of ($\pm1$) piece. The exact fill rate increased from 59.4\% for the 100 mm box to 80\% for the 150 mm box, indicating that the planner was able to maintain accurate quantity fulfillment even as the target quantity increased.

The average number of packed pieces closely matched the desired target quantities across all experiments. For target quantities of 3, 5, and 7 pieces, the system achieved average packed quantities of 3.25, 5.11, and 7.28 pieces, respectively. The corresponding mean absolute errors remained below 0.6 pieces in all cases, demonstrating reliable quantity control despite variations in object geometry and grasp outcomes.

The planning results further demonstrate the effectiveness of the proposed multi-object picking strategy. For target quantities of 3, 5, and 7 pieces, the planner generated execution plans requiring only 1.75, 2.67, and 3.14 actions on average. Compared with conventional single-piece picking, which would require 3, 5, and 7 actions respectively, the proposed framework substantially reduced the number of required manipulations.

Although additional correction actions were occasionally required due to over-picking and under-picking events, the executed actions remained significantly lower than the single-pick baseline. The average number of executed actions was 2.0, 2.78, and 3.71 for the three box sizes, corresponding to reductions of approximately 33\%, 44\%, and 47\% relative to single-piece picking. These results indicate that the proposed planner successfully exploits multi-object grasp opportunities while maintaining reliable task completion.

The normalized packing efficiency remained consistently high across all experiments, exceeding 82\% for all container sizes. Furthermore, the container capacity utilization remained close to the desired target value, ranging from 1.02 to 1.08. These results suggest that the proposed framework not only satisfies quantity requirements but also achieves effective spatial utilization of the target container.

Finally, task completion time increased with target quantity, from 21.2 s for the 100 mm box to 39.3 s for the 150 mm box. Despite this increase, the system maintained practical throughput values between 1.52 and 2.83 boxes per minute while preserving high quantity accuracy. Overall, the results demonstrate that the proposed framework can reliably perform quantity-aware food packaging while significantly reducing the number of required picking actions through multi-object manipulation and adaptive correction.

\subsection{Ablation Study}

An ablation study was conducted to evaluate the contribution of the proposed planning and graspability modules. Four methods were compared: (1) the complete proposed framework, (2) a planning ablation, (3) a grasping ablation, and (4) a single-pick baseline. All experiments were performed using the 150 mm target box corresponding to a target quantity of seven karaage pieces.

The planning ablation removes the proposed partition-based planning strategy and instead selects clusters solely based on cluster size and gripper feasibility. As a result, the planner no longer considers cluster quality, graspability scores, or global action sequences when generating a packing plan. The grasping ablation removes the graspability evaluation module, causing cluster selection to depend only on geometric planning scores without considering grasp success likelihood or execution quality. Finally, the single-pick baseline performs conventional one-by-one picking until the desired quantity is achieved.

\Figure[t][width = 0.48\textwidth]{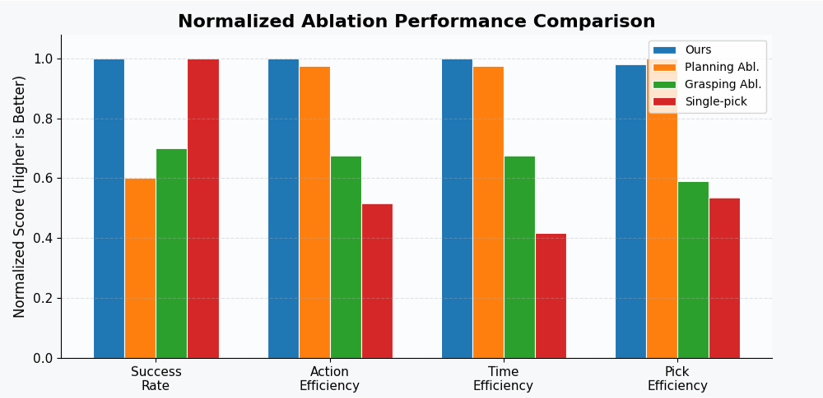}
{ \textbf{Ablation performance comparison. The performance of our proposed approach, planning module ablation, grasping module ablation and a single pick baseline approach can be seen here.}\label{fig3}}

Table~\ref{tab:ablation_results} summarizes the results. The proposed framework achieved a 100\% plan success rate and a 100\% packing success rate within a tolerance of $\pm1$ piece while requiring only 3.71 executed actions on average. The planning ablation achieved similar action efficiency when a valid plan could be found, but its plan success rate dropped to 60\%, demonstrating the importance of the partition planner in generating feasible quantity-aware action sequences. In contrast, the grasping ablation maintained a 100\% plan success rate but required substantially more execution actions (5.5 actions on average) and achieved only a 70\% packing success rate. This indicates that graspability evaluation plays a critical role in reducing grasp failures and corrective actions during execution.

Compared with the single-pick baseline, the proposed framework reduced the average number of executed actions from 7.2 to 3.71 while also reducing task completion time from 94.2 s to 39.3 s. These results demonstrate that the proposed planning and graspability modules contribute complementary benefits: the planning module improves solution feasibility and action efficiency, while the graspability module improves execution reliability and reduces the need for corrective actions.

\section{Conclusion}
This paper presented a quantity-aware robotic food packaging framework capable of efficiently transferring multiple food items from cluttered environments while satisfying predefined quantity requirements. Unlike conventional food manipulation approaches that primarily focus on single-object grasping or quantity-unaware multi-object picking, the proposed method jointly addresses quantity fulfilment, action efficiency, and execution reliability through an integrated perception and planning framework.

The proposed system combines depth-based instance segmentation, cluster evaluation, graspability-aware scoring, and partition-based planning to identify groups of food items that can be reliably grasped and efficiently packed. Furthermore, a closed-loop correction mechanism continuously monitors packing progress and replans when necessary to compensate for execution uncertainties. By explicitly considering both cluster quality and grasp feasibility during planning, the framework is able to generate globally efficient action sequences while maintaining robust task execution.

Experimental validation was conducted using karaage packaging tasks with target quantities of 3, 5, and 7 pieces. The proposed method achieved success rates of 90--100\% within a tolerance of $\pm1$ piece while maintaining packing efficiencies exceeding 82\% across all target box sizes. Compared with conventional single-piece picking, the proposed framework reduced the number of required actions by up to 47\% and reduced task completion time by more than 58\%. Ablation studies further demonstrated that both the partition planner and graspability evaluation module contribute significantly to overall system performance, with the former improving plan feasibility and the latter reducing execution failures and corrective actions.

Although this work focuses on karaage packaging, the proposed framework is applicable to a broad class of discrete food products such as nuggets, croquettes, pastries, and other irregularly shaped items that are packaged according to quantity constraints. Future work will investigate more advanced quantity estimation methods, improved grasp quality prediction, and extension of the framework to mixed-food packaging scenarios involving multiple food categories and packing constraints. Additionally, integrating learning-based perception and planning strategies may further improve scalability and adaptability in large-scale food packaging environments.



\begin{IEEEbiographynophoto}{Prashant Kumar} is a Ph.D. student in the Department of Systems Innovation at Osaka University. He received his B.Tech. in Mechanical Engineering from SRM Institute of Technology, India, in 2018, and his M.E. in Systems Innovation from Osaka University in 2023. His research interests include robotic food handling, robotic grippers, and soft robotics.

\end{IEEEbiographynophoto}

\begin{IEEEbiographynophoto}{Weiwei Wan}(Senior Member, IEEE) received the Ph.D. degree
in robotics from the Department of Mechano-Informatics, The
University of Tokyo, Tokyo, Japan, in 2013. From 2013 to 2015,
he was a Postdoctoral Research Fellow of the Japan Society for
the Promotion of Science, Tokyo, and a Visiting Researcher
with Carnegie Mellon University, Pittsburgh, PA, USA. He was
a tenure-track Research Scientist with the National Advanced
Institute of Science and Technology(AIST), Tokyo. He is currently an Associate Professor with the School of Engineering
Science, Osaka University, Osaka, Japan. His research interests
include smart manufacturing and robotic manipulation. He is
a member of RSJ.
\end{IEEEbiographynophoto}

\newpage


\begin{IEEEbiographynophoto}{Kensuke Harada}(Fellow member, IEEE) received his BS, MS, and doctoral degrees in
Mechanical Engineering from Kyoto University in 1992, 1994,
and 1997, respectively. He worked as a research associate at
Hiroshima University from 1997 to 2002. From 2002 to 2016,
he worked as a research scientist at the National Institute of
Advanced Industrial Science and Technology(AIST). For one
year from 2005 to 2006, he was a visiting scholar at the Computer Science Department of Stanford University. From 2016,
he has been working as a professor at Graduate School of
Engineering Science, Osaka University. From 2016, he has also been working as a cross-appointment fellow at National Institute of Advanced Industrial Science and Technology(AIST).
His research interests include mechanics and control of robot
manipulators and robot hands, biped locomotion, and motion
planning of robotic systems. He is a Fellow member of IEEE,
and fellow of RSJ and JSME.
\end{IEEEbiographynophoto}

\EOD

\end{document}